\documentclass[10pt,twocolumn,letterpaper]{article}

\usepackage[pagenumbers]{cvpr} % To force page numbers, e.g. for an arXiv version

\definecolor{cvprblue}{rgb}{0.21,0.49,0.74}
\usepackage[pagebackref,breaklinks,colorlinks,allcolors=cvprblue]{hyperref}
\usepackage{booktabs,graphicx}

\def\confName{CVPR}
\def\confYear{2027}

\title{TriAct: Video Object Insertion with Action, Reaction, and Interaction}
\usepackage{xspace}
\newcommand{\OURS}{TriAct\xspace}

\author{%
    \parbox{0.96\textwidth}{%
        \centering
        \mbox{Guofeng Zhang\textsuperscript{1,2,*}}%
        \hspace{0.8em}\mbox{Guoxian Song\textsuperscript{2}}%
        \hspace{0.8em}\mbox{Soo Ye Kim\textsuperscript{2}}%
        \hspace{0.8em}\mbox{Zhenghong Zhou\textsuperscript{3}}%
        \hspace{0.8em}\mbox{Yuqian Zhou\textsuperscript{2}}%
        \hspace{0.8em}\mbox{Hui Qu\textsuperscript{2}}%
        \hspace{0.8em}\mbox{Yijun Li\textsuperscript{2}}%
        \hspace{0.8em}\mbox{Xingtai Li\textsuperscript{2}}%
        \hspace{0.8em}\mbox{Alan Yuille\textsuperscript{1}}%
        \hspace{0.8em}\mbox{Zhe Lin\textsuperscript{2}}%
        \hspace{0.8em}\mbox{He Zhang\textsuperscript{2}}%
        \endgraf\vspace{4pt}%
        \mbox{\textsuperscript{1}Johns Hopkins University}%
        \hspace{1em}\mbox{\textsuperscript{2}Adobe}%
        \hspace{1em}\mbox{\textsuperscript{3}University of Rochester}%
        \endgraf
    }%
}

\begin{document}

\twocolumn[{
\renewcommand\twocolumn[1][]{#1}
\maketitle
\begin{center}
    \vspace{-3mm}
    \centering
    \includegraphics[width=\textwidth]{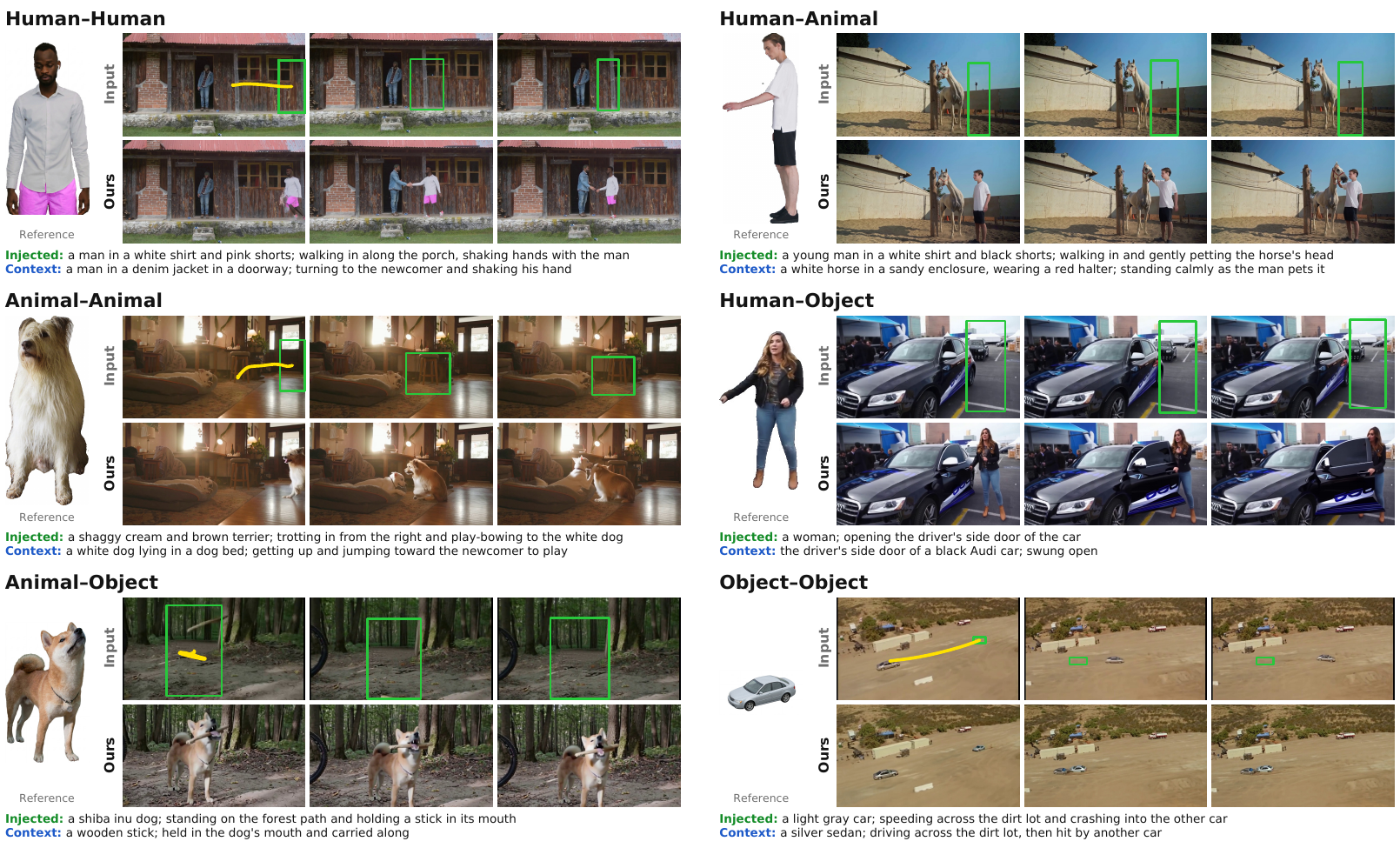}
    \vspace{-3mm}
    \captionof{figure}{We propose \OURS, a reference-guided method for responsive
video object insertion. Given a source video and a reference
image, \OURS inserts the reference subject and jointly generates
its action and the reaction of existing scene entities while
preserving scene content outside the edit region.
Bounding-box trajectories guide motion, and per-entity local
captions specify each participant's behavior. Together, the
action and reaction form an interaction involving humans,
animals, and objects.}
    \label{fig:teaser}
\end{center}
}]

\begingroup
\renewcommand{\thefootnote}{\fnsymbol{footnote}}
\footnotetext[1]{This work was done while Guofeng Zhang was an intern at Adobe Research.}
\endgroup

\begin{abstract}
Inserting a new subject into an existing video often requires
existing scene entities to respond to its actions. Reference-guided
video insertion methods typically preserve the original behavior
of these entities, limiting the interactions they can create.
We introduce Responsive Video Object Insertion, the task of
adding a reference subject to a video and generating a new
interaction between that subject and existing scene entities.
To tackle this challenge, we present \OURS, a framework guided by a reference image,
per-entity bounding-box trajectories, and local captions.
\OURS jointly generates the inserted subject's action and the
reaction of existing entities to form the requested interaction,
even when the source video contains no evidence of the event.
We construct training pairs from real and synthetic interaction
videos and selectively mask source regions that may retain cues
from the original response. An optional vision-language pipeline
translates a user's interaction request into motion and caption
controls. For evaluation, we introduce TriAct-Bench, which evaluates two settings:
restoring a recorded interaction by reinserting a removed
participant and creating a new interaction in an existing video.
On TriAct-Bench, \OURS improves reference appearance fidelity
and trajectory adherence over the compared methods. It also
achieves the highest VLM scores for interaction and reaction,
and participants in a pairwise user study prefer \OURS over
the baselines on both criteria.
\end{abstract}   
\vspace{-5mm}
\section{Introduction}

Recent advances in video generation and editing have enabled users
to modify visual content through various controls, including text
instructions, reference images, and motion controls
\cite{jiang2025vace, bai2024anything, liang2025movie, zhao2025dreaminsert}.
An appealing application is to introduce a reference subject into
an existing video and direct its behavior within the scene. For
example, a user may insert a dog that tugs on a leash held by a
person. The dog's tug is the action, the person's movement in
response is the reaction, and the two together form the interaction.
Such edits require the inserted subject to retain its reference
appearance and follow the intended motion while existing scene
entities respond appropriately. This gives users control over
how an event unfolds in the edited video.

Existing approaches to reference-guided video editing and
motion-controlled insertion primarily emphasize subject fidelity,
spatial placement, and adherence to motion conditions
\cite{tu2025videoanydoor, zhang2026hector, mou2024revideo, ku2024anyv2v}.
An inserted subject may follow its trajectory while a person in
the source video continues the original action and remains
unresponsive. Creating a new interaction may therefore require
changing the pose, motion, or behavior of an existing entity.
When the source video contains no evidence of the requested
event, the model must generate the corresponding reaction while
preserving content unrelated to the edit.

We introduce Responsive Video Object Insertion, the task of
inserting a reference into an existing video, directing
its action, and generating the reaction of existing scene
entities. To tackle this task, we present \OURS, which jointly generates the
action and reaction to realize the interaction while
preserving unrelated content in the video. Given
a source video, a reference image, per-entity
trajectories, and local captions, \OURS uses the reference to
specify the inserted subject's appearance and the trajectories
and captions to guide each participant's motion and behavior.
As shown in Figure~\ref{fig:teaser}, \OURS supports diverse types of interactions, including human--human,
human--animal, human--object, animal--animal, animal--object,
and object--object.

Learning this capability also presents a data challenge. A
natural way to construct paired supervision for object insertion
is to remove one participant from a video and train a model to
reconstruct the original clip. The remaining entities may still
exhibit reactions that reveal the missing interaction, allowing
the model to reuse a response already present in the source.
We construct training pairs from real and synthetic interaction
videos and selectively mask regions that may retain cues from
the original reaction. The model then reconstructs the inserted
subject's action and the existing entities' reactions together,
preparing it to edit source videos where the requested event
has yet to occur.

To evaluate this, we introduce TriAct-Bench with two subsets. In TriAct-VOID,
we use VOID~\cite{motamed2026void} to remove one participant
from a recorded interaction and derive controls from the original
video to guide reinsertion. In TriAct-Custom, we specify new
interactions in existing videos. We measure reference appearance
fidelity, trajectory adherence, and background preservation using
automatic metrics, and assess interaction and reaction through
VLM scoring and a pairwise user study. Compared with existing
methods, \OURS improves reference appearance fidelity and
trajectory adherence, achieves the highest VLM scores for
interaction and reaction, and is preferred by human evaluators
on both criteria across both benchmark subsets. Our contributions
are threefold. First, we define Responsive Video Object Insertion
as the joint generation of an inserted subject's action and the
reactions of existing scene entities. Second, we introduce \OURS,
which combines per-entity controls with a training strategy that
masks residual reaction cues. Third, we introduce TriAct-Bench and
evaluate \OURS using automatic metrics, VLM scores, and human
preferences.
\section{Related Work}
\begin{figure*}[t]
    \vspace{-3mm}
    \centering
    \includegraphics[width=\textwidth]{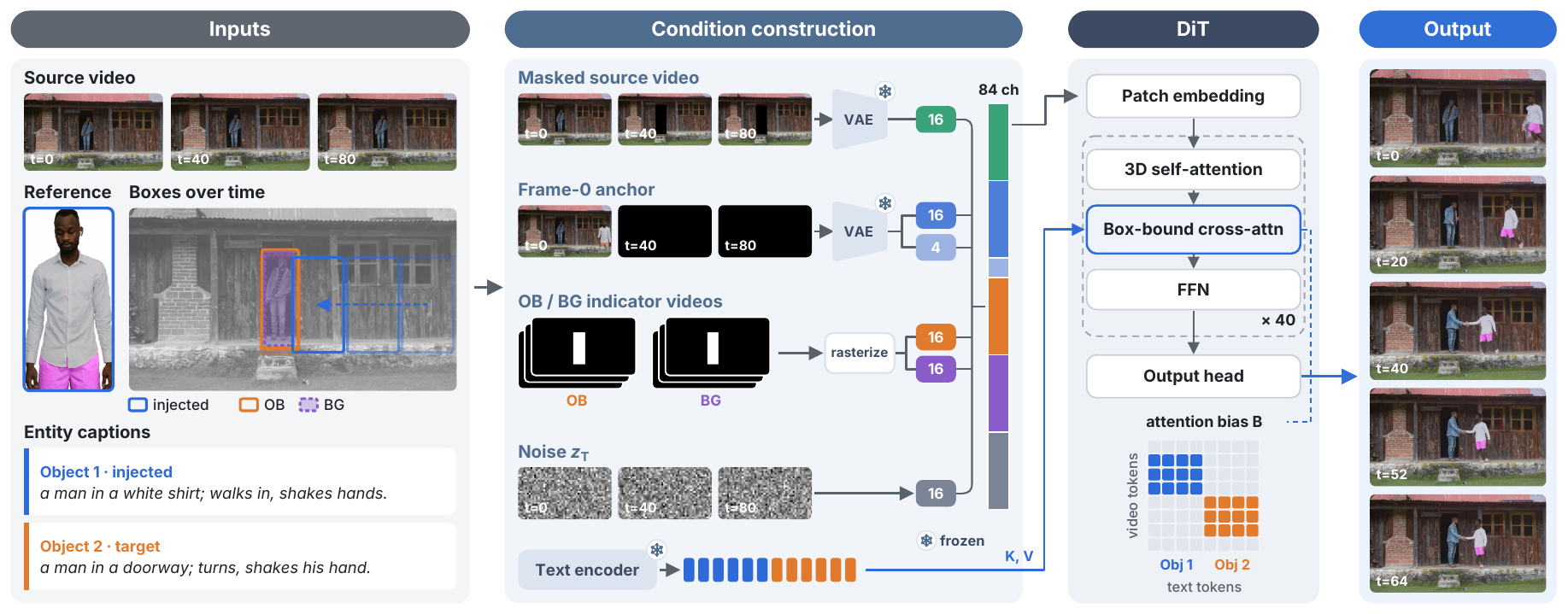}
    \vspace{-7mm}
    \caption{\textbf{Overview of \OURS.} Given a source video, a reference
image, bounding-box trajectories, and per-entity local captions,
\OURS jointly generates the inserted subject's action and the
reactions of existing scene entities to produce the requested
interaction. Visual conditions comprise the masked source video,
a first-frame appearance anchor, and spatial indicators for
entity synthesis and background inpainting. The anchor places
the reference subject in the source scene. These conditions are
concatenated with the noisy video latent and processed by a DiT
backbone. Box-bound cross-attention associates each entity's
local caption with its spatial region.}
    \vspace{-3mm}
    \label{fig:model_pipeline}
\end{figure*}

\subsection{Trajectory-Controlled Video Generation}

Trajectory-based methods control video motion through point
paths, bounding boxes, and motion fields. MotionCtrl,
DragNUWA, and DragAnything explore complementary
representations for camera and object
motion~\cite{wang2024motionctrl,yin2023dragnuwa,wu2024draganything},
while TrailBlazer and FreeTraj achieve training-free control
through attention and noise
manipulation~\cite{ma2024trailblazer,qiu2024freetraj}.
Motion-I2V and Tora incorporate explicit motion modeling and
trajectory conditioning~\cite{shi2024motion,zhang2025tora}.
ATI uses trajectories to control camera movement, object
translation, and local deformation~\cite{wang2025ati}, while
Motion Prompting supports sparse and dense motion
constraints~\cite{geng2025motion}. TGT associates trajectories
with local captions to control subject semantics and
motion~\cite{zhang2026tgt}. We use per-entity trajectories
and local captions to guide both an inserted subject's
actions and the responses of entities in the source video
during the interaction.

\subsection{Reference-Guided Video Insertion and Editing}

Reference-guided generation preserves subject appearance from
visual examples, with VideoBooth, Phantom, Movie Weaver, and
ConceptMaster supporting single- or multi-subject
customization~\cite{jiang2024videobooth,liu2025phantom,liang2025movie,huang2025conceptmaster}.
HECTOR combines image and video references with per-entity
trajectories for compositional video generation~\cite{zhang2026hector}.
For editing existing videos, AnyV2V, VideoSwap, and ReVideo
propagate visual edits or coordinate content and motion
changes~\cite{ku2024anyv2v,gu2024videoswap,mou2024revideo}, while
VACE and HunyuanCustom support broader conditioning
interfaces~\cite{jiang2025vace,hu2025hunyuancustom}. VideoAnydoor
and DreamInsert directly combine reference appearance with motion
guidance for object insertion~\cite{tu2025videoanydoor,zhao2025dreaminsert}.
InsertAnywhere additionally addresses geometric placement and
optical effects~\cite{jin2026insertanywhere}. We focus on
coordinating insertion with changes to existing entities while
preserving unrelated source content.

\subsection{Interaction-Aware Video Editing}

Interaction-aware editing accounts for changes beyond an edited
object's boundaries. In images, ObjectDrop studies counterfactual
object removal and insertion~\cite{winter2024objectdrop}. In video,
ROSE addresses object-associated effects such as shadows and
reflections~\cite{miao2026rose}, and VOID removes objects while
revising the downstream physical consequences of their
removal~\cite{motamed2026void}. PhysGen combines simulation with
video generation to produce physically grounded
dynamics~\cite{liu2024physgen}. DynaEdit supports action and
dynamics editing in videos~\cite{kulikov2026versatile}, while
ALIVE studies first-frame-guided video insertion with coherent
interactions~\cite{zhou2026alive}. In Responsive Video Object
Insertion, we use reference appearance, explicit trajectories,
and local captions to guide the inserted subject's action and
the reactions of existing scene entities. During training, we
mask regions where a reaction to a removed participant may
remain visible, encouraging \OURS to generate the reaction
from the supplied controls.
\section{Method}
\label{sec:method}

\begin{figure*}[t]
    \vspace{-3mm}
    \centering
    \includegraphics[width=\textwidth]{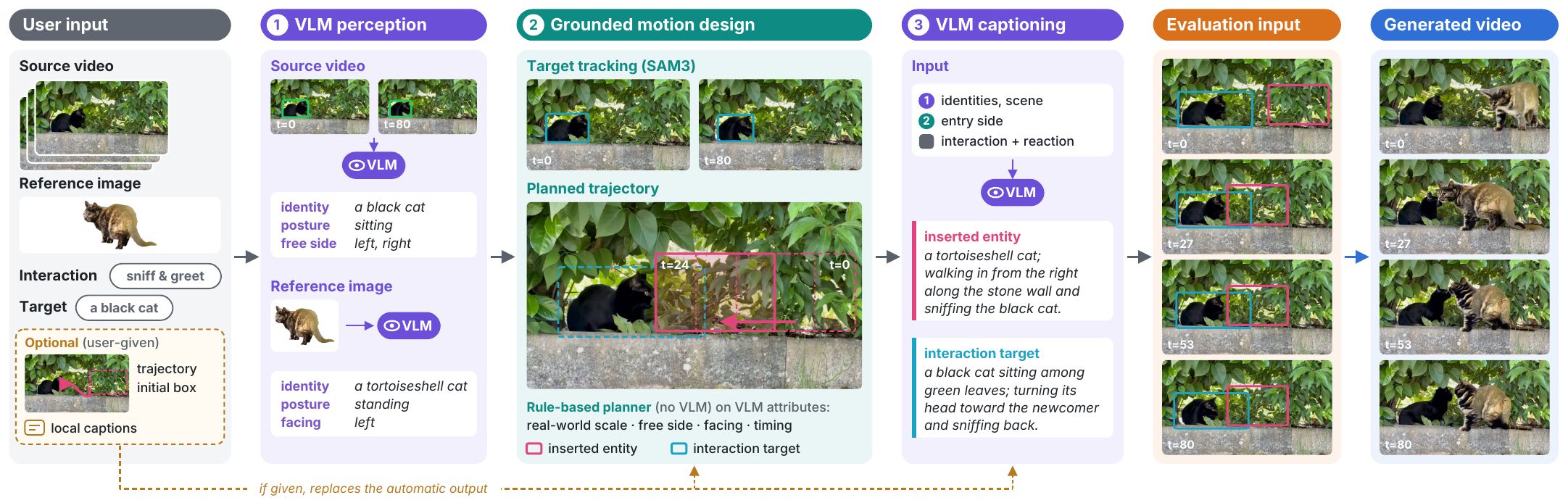}
    \vspace{-6mm}
    \caption{
    \textbf{VLM-assisted inference pipeline.} Given a source video,
a reference image, an interaction request, and a selected target,
the VLM identifies entity attributes and scene constraints.
A rule-based planner combines these attributes with SAM3 target
tracking to construct bounding-box trajectories. The VLM then
generates local captions describing each entity's appearance,
action, and response. Users can optionally provide trajectories,
an initial bounding box, or local captions to customize the
automatically constructed conditions.
    }
    \vspace{-3mm}
    \label{fig:vlm_infer}
\end{figure*}

We present \OURS for Responsive Video Object Insertion.
The framework uses a reference image, box trajectories, and
per-entity local captions to jointly generate the inserted
subject's action and the reactions of existing scene entities
while preserving unrelated scene content.
Together, these behaviors form the requested interaction.
We first describe how we construct interaction training pairs,
then introduce the generation model and the VLM-assisted
pipeline that translates user requests into generation controls.

\subsection{Interaction Data Construction}
\label{sec:interaction_data}

We construct interaction training pairs from synthetic
and real-world videos. Each pair consists of an
object-present target video $Y$ and an object-absent
source video $X$. We select one participant as the
insertion subject and refer to its interaction partners
as context entities. A vision-language model (VLM),
implemented with Qwen3-VL~\cite{bai2025qwen3}, assists
video filtering and entity-level caption annotation.

\textbf{Synthetic and real-world pairs.}
Following the rendering-based construction
of ALIVE~\cite{zhou2026alive}, we use 3D assets from
SpaceTimePilot and HUMOTO~\cite{huang2025spacetimepilot,lu2025humoto}
and select animation segments containing interactions
between scene entities. We render these textured scenes
from multiple viewpoints, primarily third-person views
supplemented by first-person views. For each viewpoint,
we render the scene with and without the insertion
subject while keeping the camera settings and the
remaining entities' animations unchanged. These renders
directly provide aligned source--target pairs without
a learned object-removal step.
For real-world data, we curate clips from
HOIGen-1M~\cite{liu2025hoigen}, using the VLM to select
videos with visible participants and valid interactions.
We segment and track the selected subject with
SAM3~\cite{carion2026sam}, then remove it using
UnderEraser~\cite{liu2026understanding} to obtain $X$,
retaining the original video as $Y$.

\textbf{Entity references and local captions.}
For each video, we annotate $N\geq 2$ interacting
entities. For every entity $i$, we obtain per-frame
segmentation masks and enclosing bounding boxes,
forming a box trajectory
$\mathcal{B}_i=\{b_{i,t}\}_{t=0}^{T-1}$.
The VLM generates a separate local caption $c_i$
describing each participant's appearance, action,
and interaction with the other entities. These
captions jointly guide the insertion subject's behavior
and the context entities' corresponding responses.
For the selected insertion subject $s$, we randomly
sample a frame in which it is fully visible and extract
its masked crop as the appearance reference $R_s$,
rather than restricting reference extraction to the
first frame. The resulting conditions comprise $R_s$
and the entity-associated guidance
$\{(\mathcal{B}_i,c_i)\}_{i=1}^{N}$.
When both participants in a two-entity interaction
are suitable insertion subjects, we exchange their
roles to construct two directional examples.

\textbf{Synthesis and inpainting masks.}
Inspired by the separation of object synthesis and
background inpainting in
TRACE~\cite{phung2026traceobjectmotionediting},
we construct two types of spatial conditions.
The object-synthesis mask $M^{\mathrm{syn}}$ is
obtained by rasterizing the tracked box trajectories
in the target video, indicating where the participating
entities should be generated. The background-inpainting
mask $M^{\mathrm{inp}}$ is randomly generated during
training to specify additional regions for background
reconstruction. We mask the corresponding regions
in the source conditioning video. In particular,
masking the context entities' synthesis regions after
the first frame suppresses their pre-existing responses
to the removed subject while preserving their initial
appearance. Reconstruction of $Y$ therefore supervises
entity synthesis, background completion, and the
generation of coordinated interactions.

\subsection{Responsive Video Object Insertion}
\label{sec:model}

Given a source video $X$ without the insertion subject, a
reference image $R_s$, and per-entity conditions
$\{(\mathcal{B}_i,c_i)\}_{i=1}^{N}$, \OURS generates the
inserted subject's action and the context entities' reactions
in the same video. We build on a pretrained Wan2.2 I2V
model~\cite{wan2025wan} and extend its conditioning with the
source video and the synthesis and inpainting masks defined
in Section~\ref{sec:interaction_data}. These conditions guide
the interaction within the specified spatial regions while
preserving unrelated scene content. Figure~\ref{fig:model_pipeline}
shows how we construct the visual conditions and use box-bound
cross-attention to associate each entity with its local caption.

\textbf{Reference injection and entity grounding.}
We combine visual appearance references with entity-level textual
descriptions and spatial conditions to specify the participants
and their intended interaction. We construct an anchor image
$A_0$ by composing the reference subject with the initial
appearances of the context entities according to the specified
layout. A frozen video variational autoencoder
(VAE)~\cite{wan2025wan} maps this anchor to an appearance latent
$z^{\mathrm{app}}$, supplied through the backbone's first-frame
conditioning pathway together with its conditioning mask
$m^{\mathrm{app}}$. The anchor provides visual appearance and
the initial arrangement of the interacting entities, while box
trajectories and local captions describe how the interaction
should unfold.

Each participating entity is associated with a local
caption $c_i$ and a box trajectory $\mathcal{B}_i$:
the inserted subject's caption describes its
appearance and intended action, while the context
entities' captions describe their appearances,
movements, and responses. We independently encode
each caption using the frozen umT5 text
encoder~\cite{chung2023unimax} and concatenate
the resulting text-token sequences. This preserves
an explicit association between each entity and
its caption's token span, without requiring a
global video caption.
Similar to previous controllable video generation
work~\cite{zhang2026tgt,zhang2026hector,wang2025world},
we spatially ground local descriptions to guide
individual entities along their specified trajectories.
Specifically, we introduce a box-dependent bias in cross-attention:
\begin{equation}
    \operatorname{Attn}(Q,K,V)
    =
    \operatorname{softmax}
    \left(
        \frac{QK^\top}{\sqrt{d}}+B
    \right)V,
\end{equation}
where $Q$ contains video-token queries, $K$ and $V$
are keys and values derived from the concatenated
text-token sequences, and $d$ is the query--key
dimension. Let $\Omega_{i,t}$ denote entity $i$'s
box region at frame $t$, and $\mathcal{K}_i$ the
token indices of caption $c_i$ in the concatenated
sequence. For a visible entity, we assign
$B_{qk}=\log w$, with $w>1$, when the video query
lies within $\Omega_{i,t}$ and
$k\in\mathcal{K}_i$; all other entries receive
zero bias. This soft weighting encourages each
region to attend to its associated description
without blocking access to other entities' captions,
supporting both local action control and coordinated
interaction generation.

\textbf{Joint generation of action and reaction.}
To generate the reactions of existing entities, we condition
the model on a masked source video $\widetilde{X}$. The mask
withholds regions to be regenerated while retaining the
surrounding scene. As described in
Section~\ref{sec:interaction_data}, we retain the context
entities' initial appearances and mask their synthesis regions
in subsequent frames to reduce cues from pre-existing reactions.
The synthesis mask $M^{\mathrm{syn}}$ specifies where entities
should be generated, and the inpainting mask $M^{\mathrm{inp}}$
specifies where the background should be reconstructed. This
allows an entity to move to a new position while the model
fills in the region it previously occupied in the source video.

We encode $\widetilde{X}$ with the frozen VAE to obtain
$z^{\mathrm{src}}$ and concatenate the conditions with the
noisy latent $z_\tau$:
\begin{equation}
    h_\tau=\operatorname{Concat}\big[
        z_\tau,z^{\mathrm{app}},m^{\mathrm{app}},
        z^{\mathrm{src}},
        \bar{M}^{\mathrm{syn}},
        \bar{M}^{\mathrm{inp}}
    \big],
\end{equation}
where $\bar{M}^{\mathrm{syn}}$ and $\bar{M}^{\mathrm{inp}}$
denote the latent-resolution conditioning tensors constructed
from the two masks. We expand the input patch embedding to
accommodate these additional conditions. Within each DiT block,
box-bound cross-attention links each participant's region to
its local caption, while spatiotemporal self-attention connects
video tokens across participants and the surrounding scene.
The model generates the inserted subject's action and the
context entities' reactions jointly in a single denoising
process to produce the requested interaction.

We train the conditional generator to reconstruct
the target video $Y$ using the backbone's
flow-matching objective:
\begin{equation}
    \mathcal{L}
    =
    \mathbb{E}_{Y,\epsilon,\tau,\mathcal{C}}
    \left[
        \left\|
            v_\theta(h_\tau,\tau,C_{\mathrm{text}})
            -
            v_\tau^\star
        \right\|_2^2
    \right],
\end{equation}
where $\mathcal{C}$ denotes the full set of
conditioning inputs, $C_{\mathrm{text}}$ denotes
the encoded local captions, and $v_\tau^\star$
is the target latent velocity. Joint reconstruction
supervises reference-subject generation, context
responses, and background completion. At inference,
the predicted clean video latent is decoded by
the VAE to obtain the edited video.

\begin{table*}[t]
  \centering
  \caption{\textbf{Results on TriAct-Custom.}
This subset evaluates newly specified interactions in existing videos
using subjects from separate videos.
Best and second-best standard metrics and VLM scores are shown
in \textbf{bold} and \underline{underlined}, respectively.
Human preference is the percentage of votes favoring \OURS
over the listed baseline, with ties included in the denominator.
Across the six baselines, Spearman's $\rho$ between
\OURS's VLM score advantage and its human preference rate
is $0.928$ for interaction and $0.943$ for reaction.}
  \label{tab:custom_samples}
  \small
  \setlength{\tabcolsep}{4pt}
  \renewcommand{\arraystretch}{1.15}
  \resizebox{\textwidth}{!}{%
    \begin{tabular}{@{}l*{10}{c}@{}}
      \toprule
      & \multicolumn{6}{c}{\textbf{Standard Metrics}}
      & \multicolumn{2}{c}{\textbf{VLM Scores}}
      & \multicolumn{2}{c}{\textbf{Human Preference (\%)}} \\
      \cmidrule(lr){2-7}
      \cmidrule(lr){8-9}
      \cmidrule(lr){10-11}
      \textbf{Method}
      & BG-PSNR$\uparrow$ & R-CLIP-I$\uparrow$ & R-DINO$\uparrow$
      & R-CLIP-T$\uparrow$ & mIoU$\uparrow$ & CD$\downarrow$
      & Interaction$\uparrow$ & Reaction$\uparrow$
      & Interaction & Reaction \\
      \midrule
      Gemini Omni Flash 1.1
      & 26.47 & 0.814 & 0.643 & \underline{0.290} & 0.217 & 0.107
      & \underline{3.40} & 2.53 & 70 & 82 \\
      Runway Aleph 2
      & \textbf{34.74} & \underline{0.826} & 0.701 & 0.282
      & \underline{0.364} & \underline{0.077}
      & 2.60 & 1.85 & 84 & 96 \\
      MiniMax H3
      & 21.42 & 0.813 & 0.659 & 0.282 & 0.255 & 0.092
      & 3.35 & \underline{2.63} & 56 & 78 \\
      Bernini-v2
      & \underline{31.42} & 0.813 & 0.652 & 0.277 & 0.208 & 0.124
      & 3.05 & 2.23 & 80 & 90 \\
      UniVideo
      & 20.07 & 0.754 & \underline{0.724} & 0.249 & 0.207 & 0.126
      & 1.70 & 1.28 & 100 & 100 \\
      VIVA
      & 23.77 & 0.764 & 0.703 & 0.255 & 0.177 & 0.159
      & 1.35 & 1.03 & 100 & 98 \\
      \midrule
      \OURS
      & 28.82 & \textbf{0.836} & \textbf{0.739} & \textbf{0.292}
      & \textbf{0.552} & \textbf{0.038}
      & \textbf{3.43} & \textbf{3.15} & -- & -- \\
      \bottomrule
    \end{tabular}%
  }
\end{table*}

\begin{table*}[t]
  \centering
  \caption{\textbf{Results on TriAct-VOID.}
  This subset uses controls from recorded interactions and
  source videos edited with VOID to remove a participant and its
  interaction effects. Best and second-best scores are shown in \textbf{bold} and \underline{underlined},
  respectively. Human preference is the percentage of votes
  favoring \OURS over the listed baseline, with ties included in
  the denominator. Across the six baselines, Spearman's $\rho$ between
\OURS's VLM score advantage and its human preference rate
is $0.943$ for interaction and $0.912$ for reaction.}
  \label{tab:gt_dataset}
  \small
  \setlength{\tabcolsep}{4pt}
  \renewcommand{\arraystretch}{1.15}
  \resizebox{\textwidth}{!}{%
    \begin{tabular}{@{}l*{10}{c}@{}}
      \toprule
      & \multicolumn{6}{c}{\textbf{Standard Metrics}}
      & \multicolumn{2}{c}{\textbf{VLM Scores}}
      & \multicolumn{2}{c}{\textbf{Human Preference (\%)}} \\
      \cmidrule(lr){2-7}
      \cmidrule(lr){8-9}
      \cmidrule(lr){10-11}
      \textbf{Method}
      & BG-PSNR$\uparrow$ & R-CLIP-I$\uparrow$ & R-DINO$\uparrow$
      & R-CLIP-T$\uparrow$ & mIoU$\uparrow$ & CD$\downarrow$
      & Interaction$\uparrow$ & Reaction$\uparrow$
      & Interaction & Reaction \\
      \midrule
      Gemini Omni Flash 1.1
      & 26.01 & 0.811 & 0.677 & 0.252 & 0.395 & 0.105
      & \underline{3.75} & \underline{3.18} & 54 & 76 \\
      Runway Aleph 2
      & \textbf{33.62} & 0.792 & 0.653 & 0.238 & 0.381 & 0.103
      & 2.75 & 2.38 & 72 & 82 \\
      MiniMax H3
      & 22.68 & 0.859 & 0.734 & 0.258
      & \underline{0.451} & \underline{0.101}
      & 3.58 & 3.05 & 64 & 72 \\
      Bernini-v2
      & \underline{32.48} & 0.849 & 0.714 & 0.258 & 0.337 & 0.124
      & 3.13 & 2.40 & 74 & 82 \\
      UniVideo
      & 19.64 & 0.827 & 0.725 & 0.242 & 0.320 & 0.131
      & 1.80 & 1.30 & 96 & 100 \\
      VIVA
      & 19.71 & \underline{0.868} & \underline{0.759}
      & \underline{0.261} & 0.371 & 0.125
      & 1.75 & 1.15 & 98 & 100 \\
      \midrule
      \OURS
      & 28.54 & \textbf{0.878} & \textbf{0.784} & \textbf{0.267}
      & \textbf{0.563} & \textbf{0.054}
      & \textbf{3.83} & \textbf{3.33} & -- & -- \\
      \bottomrule
    \end{tabular}%
  }
\end{table*}

\subsection{VLM-Assisted Inference}
\label{sec:vlm_inference}

Our generation model uses per-frame bounding boxes
and entity-level captions.
Although this interface supports precise editing,
manually specifying bounding box sequences is
cumbersome. As shown in Figure~\ref{fig:vlm_infer}, we combine
VLM-based perception and captioning with rule-based
motion planning to construct these conditions from a
source video, a reference image, an interaction request,
and a specified interaction target. Users may also
provide trajectories or bounding boxes specifying
placement and scale. Otherwise, the pipeline proposes
these controls automatically.

\textbf{Scene perception and motion planning.}
We use Qwen3-VL~\cite{bai2025qwen3} to identify the
target's appearance, posture, and available entry directions,
as well as the inserted subject's appearance, pose, and facing
direction from the reference image.
SAM3~\cite{carion2026sam} tracks the target in the source video.
A rule-based planner uses these observations to construct
the inserted subject's bounding-box trajectory, accounting
for relative scale, entry direction, and interaction timing.
For the context entity, we use its tracked boxes to define
the inpainting region and expand them in the expected
direction of motion to define the synthesis region, leaving
room for the entity to respond. A user-provided trajectory
can replace the planned trajectory, and a single bounding
box can specify a fixed region throughout the clip.

\textbf{Entity-level interaction captioning.}
Given the visual inputs, planned motion, and
interaction request, the VLM generates a local
caption for each participating entity. Each caption
combines an appearance description with the entity's
intended action or response, establishing a semantic
association between the participant and its role
in the interaction. For example, a greeting request
may yield ``a tortoiseshell cat walking in from
the right and sniffing the black cat'' for the
inserted subject, and ``a black cat sitting among
green leaves, turning its head toward the newcomer
and sniffing back'' for the interaction target.
The reference image provides detailed visual
appearance, while the captions identify the
participants and describe their
behavior. Together with the box sequences,
these captions form the structured conditions
passed to the generation model.

\section{Experiments}

\begin{figure*}[t]
    \vspace{-3mm}
    \centering
    \includegraphics[width=\textwidth]{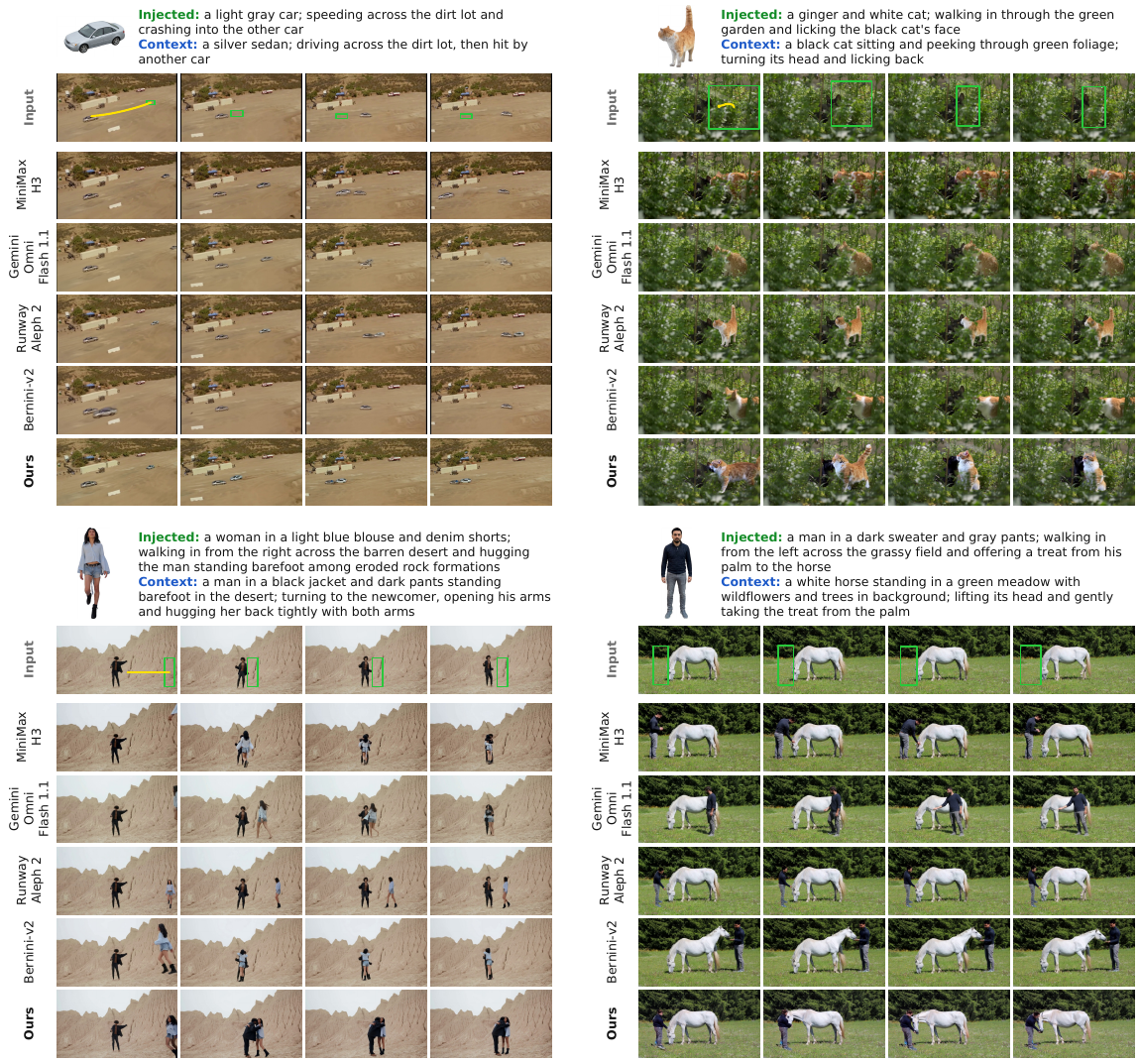}
    \vspace{-3mm}
    \caption{
    Qualitative comparison across four interaction
scenarios. Each example shows the reference
subject, entity-specific descriptions, source
frames with spatial controls, and sampled output
frames from different methods.
\OURS generates coordinated actions and context
responses while maintaining the reference subject's
appearance and preserving scene content outside the edit region.
    }
    \vspace{-2mm}
    \label{fig:qual}
\end{figure*}

\begin{figure*}[t]
    \centering
    \includegraphics[width=\textwidth]{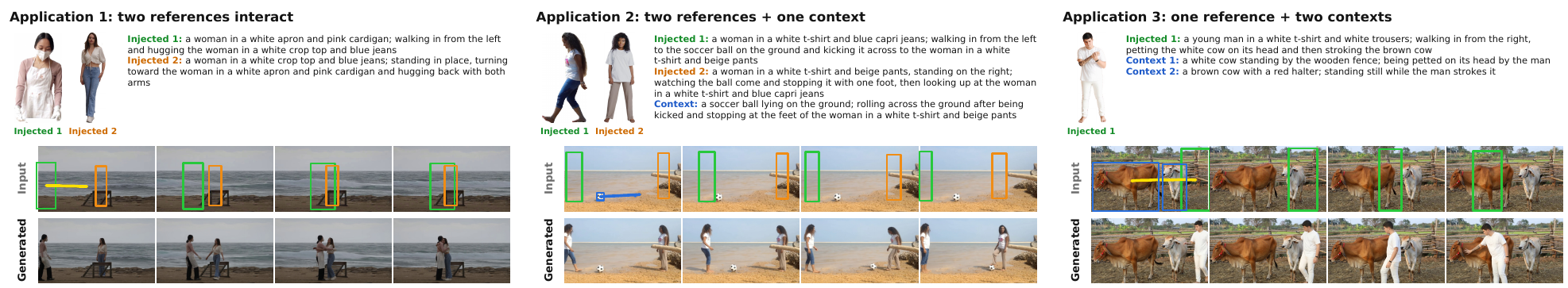}
    \caption{
The same framework also extends to different combinations
of inserted subjects and context entities. \textbf{Left:} Two subjects
inserted from separate reference images turn toward each other and hug.
\textbf{Middle:} Two inserted subjects pass a soccer ball already present
in the source video. \textbf{Right:} One inserted subject interacts with
two context entities in sequence, petting the white cow and then the
brown cow.
    }
    \vspace{-2mm}
    \label{fig:application}
\end{figure*}

\subsection{Experimental Details}

\noindent\hspace*{\parindent}\textbf{Dataset.}
We train in two stages. Stage 1 uses
234K object-insertion editing pairs from an internal
video-editing dataset, with samples assigned equally
to reference-guided insertion and object relocation with background completion~\cite{phung2026traceobjectmotionediting}.
Stage 2 uses approximately 49K synthetic pairs from
24K rendered HUMOTO clips~\cite{lu2025humoto} and
95K real-world pairs constructed from
HOIGen-1M~\cite{liu2025hoigen}, following
Section~\ref{sec:interaction_data}.
TriAct-Bench comprises two subsets of 40 cases each.
\textit{TriAct-VOID} starts from recorded interactions.
We apply VOID~\cite{motamed2026void} to remove one participant
and its interaction effects, producing the source video.
The original recording provides the reference crop and guides
the specification of trajectories and local captions.
\textit{TriAct-Custom} pairs unedited source clips with subjects
from separate videos. Trajectories and local captions specify
new interactions between the participating entities in these clips.

\textbf{Baselines.}
We compare against Gemini Omni Flash 1.1
Editing~\cite{google2026geminiomni},
Runway Aleph 2~\cite{runway2026aleph2},
Bernini-v2~\cite{team2026bernini},
UniVideo~\cite{wei2026univideo},
VIVA~\cite{cong2026viva},
and MiniMax H3~\cite{minimax2026h3}.
Since these baseline interfaces do not accept
trajectory inputs, we provide the source video,
reference image, and a shared editing instruction
describing the inserted subject, its entry path
or placement, the interaction, and the expected
context response. For Runway Aleph 2, which lacks
a separate reference-image input, we paste the
reference into the first source frame as an edited
keyframe.

\textbf{Evaluation metrics.}
We use six metrics. BG-PSNR measures background
preservation outside the edit region. R-CLIP-I and R-DINO
measure the inserted subject's appearance fidelity to the
reference image~\cite{radford2021learning,caron2021emerging},
while R-CLIP-T measures alignment with its local appearance
description. Mean intersection-over-union (mIoU) and normalized
centroid distance (CD) measure trajectory adherence using boxes
tracked by SAM3~\cite{carion2026sam}. We compare the detected
boxes with those along the specified trajectories. We use Gemini 3.1
Pro~\cite{google2026gemini31pro} to score interaction and
reaction on a 0--5 scale per criterion. In a pairwise user study,
participants compare \OURS with each baseline on the same two
criteria. We report the share of votes favoring \OURS, with
ties included in the denominator. For each criterion and subset,
we compute Spearman's $\rho$ across the six baselines between
the mean VLM score advantage of \OURS over each baseline and
the corresponding human preference rate. The supplementary
material provides more metric definitions, evaluation protocol, and user-study setting.

\textbf{Implementation details.}
We initialize from Wan2.2 I2V~\cite{wan2025wan},
expanding its input from 36 to 84 channels with
zero-initialized weights for the additional channels.
We fine-tune the full DiT while keeping the VAE
and text encoder frozen. Local captions are encoded
separately and concatenated, with spatial
cross-attention weight $w=30$.
Training uses 48 NVIDIA A100 80GB GPUs with a
global batch size of 6, covering
1 and 3 epochs in Stages 1 and 2, respectively.
In Stage 2, synthetic and real-world samples
are drawn at a ratio of $1:2$.
We use AdamW~\cite{loshchilov2017decoupled}
with a learning rate of $10^{-5}$ and weight
decay of 0.01, optimizing a flow-matching velocity
objective~\cite{lipman2022flow}.
Training clips contain 81 frames with a
maximum spatial area of $832\times480$.
Text conditioning is dropped
with probability 0.1 at training, and we adopt a text guidance scale of 5.0 at inference.

\subsection{Results}
\textbf{Quantitative comparison.}
Tables~\ref{tab:custom_samples} and~\ref{tab:gt_dataset}
compare methods on TriAct-Custom and TriAct-VOID.
On both subsets, \OURS leads on reference appearance fidelity,
crop--text alignment, and trajectory adherence as measured by
mIoU and CD. \OURS also receives the highest VLM scores
for interaction and reaction on both subsets. In the pairwise
user study, \OURS receives a majority of votes against each
baseline on interaction and reaction in both subsets. Across baselines,
larger VLM score advantages for \OURS generally correspond
to higher human preference rates.

\textbf{Qualitative comparison.}
Figure~\ref{fig:qual} compares \OURS with four
representative baselines across diverse interaction types.
\OURS produces interactions across
these scenarios, including the human--human example,
where the man turns toward the approaching woman
and reciprocates her embrace.
Some commercial baselines also handle this hugging
interaction well, but their performance is less
consistent across other interaction types.
In particular, inserting the reference subject
does not always induce an appropriate response
from the existing entity, which may continue
its original behavior even as the subject approaches.
For example, the horse can remain grazing despite
the inserted person's attempt to feed it, while
the cats may appear together without clearly
engaging in the requested greeting.
\OURS more consistently couples the inserted
subject's actions with the context response,
as illustrated by the horse raising its head
toward the offered hand and the cats turning
toward each other.
Together with the car collision example, these
results highlight the benefits of jointly modeling
subject insertion and context adaptation. More examples are available in the supplementary material.

\subsection{Ablation Study}
Table~\ref{tab:training_ablation} compares the full model with
two variants that omit Stage~1 pretraining or synthetic
interaction data in Stage~2. Omitting Stage~1 lowers reference
appearance fidelity, BG-PSNR, and both VLM scores on both
subsets. The drop in reaction scores is particularly pronounced,
from 3.15 to 2.60 on TriAct-Custom and from 3.33 to 2.80 on
TriAct-VOID. Including synthetic data in Stage~2 improves
trajectory adherence and raises the VLM scores for interaction
and reaction on both subsets. In particular, it increases mIoU
from 0.468 to 0.552 on TriAct-Custom and from 0.484 to 0.563
on TriAct-VOID, while reducing centroid distance on both.
The variant trained on real data alone in Stage~2 achieves
higher BG-PSNR on TriAct-Custom and higher R-DINO on
TriAct-VOID. The full model achieves the best trajectory
adherence and the highest VLM scores for both interaction
and reaction on both subsets.

\subsection{Applications}
The per-entity conditioning in \OURS naturally extends to
interactions with multiple inserted subjects, multiple context
entities, or both within a single edited video. Each participant
is associated with a bounding-box trajectory and a local caption,
and each inserted subject is specified by a separate reference
image. Figure~\ref{fig:application} illustrates three configurations.
On the left, two inserted subjects retain their distinct
reference appearances as one approaches the other, who turns
toward her, and they embrace. In the middle, one inserted
subject kicks a soccer ball present in the source video, and
the other stops it with her foot, coordinating their actions
through the ball's motion. On the right, an inserted person
interacts with two context entities in sequence, petting the
white cow before moving on to the brown cow.

\begin{table}[t]
    \centering
    \caption{\textbf{Training ablation.}
    $-$S1 omits Stage~1 pretraining, $-$Syn omits synthetic data
    in Stage~2, and Full is our final setting. Bold marks the best result for each metric within each subset.}
    \label{tab:training_ablation}
    \footnotesize
    \setlength{\tabcolsep}{3pt}
    \renewcommand{\arraystretch}{1.05}
    \begin{tabular*}{\columnwidth}{@{\extracolsep{\fill}}l*{6}{c}@{}}
        \toprule
        & \multicolumn{3}{c}{\textbf{TriAct-Custom}}
        & \multicolumn{3}{c}{\textbf{TriAct-VOID}} \\
        \cmidrule(lr){2-4}
        \cmidrule(lr){5-7}
        \textbf{Metric} & $-$S1 & $-$Syn & Full
                        & $-$S1 & $-$Syn & Full \\
        \midrule
        BG-PSNR$\uparrow$
        & 26.95 & \textbf{29.06} & 28.82
        & 26.72 & 28.06 & \textbf{28.54} \\
        R-CLIP-I$\uparrow$
        & 0.812 & 0.827 & \textbf{0.836}
        & 0.851 & 0.869 & \textbf{0.878} \\
        R-DINO$\uparrow$
        & 0.708 & 0.725 & \textbf{0.739}
        & 0.751 & \textbf{0.788} & 0.784 \\
        R-CLIP-T$\uparrow$
        & 0.281 & 0.285 & \textbf{0.292}
        & 0.255 & 0.260 & \textbf{0.267} \\
        mIoU$\uparrow$
        & 0.491 & 0.468 & \textbf{0.552}
        & 0.506 & 0.484 & \textbf{0.563} \\
        CD$\downarrow$
        & 0.050 & 0.057 & \textbf{0.038}
        & 0.069 & 0.077 & \textbf{0.054} \\
        \midrule
        Interaction$\uparrow$
        & 3.10 & 3.25 & \textbf{3.43}
        & 3.45 & 3.65 & \textbf{3.83} \\
        Reaction$\uparrow$
        & 2.60 & 2.80 & \textbf{3.15}
        & 2.80 & 3.00 & \textbf{3.33} \\
        \bottomrule
    \end{tabular*}
\end{table}
\section{Conclusion}
We presented \OURS, a framework for inserting
reference subjects into existing videos while
enabling interactions with context entities.
By combining reference appearance, entity-specific
descriptions, and trajectory guidance, \OURS
jointly generates the inserted subject and adapts
the behavior of existing participants.
Our training pipeline combines object-insertion
pretraining with synthetic and real-world
interaction data, while VLM-assisted inference
reduces the effort of specifying motion and
interaction conditions from a user request.
Experiments on TriAct-Bench demonstrate improved
subject fidelity, trajectory adherence, and
interaction and reaction performance.
In a pairwise user study, participants favored
\OURS for both interaction and reaction across
the two benchmark subsets.
Qualitative examples also show how the framework
can coordinate multiple inserted subjects and
existing scene entities within a single edit.
These results support interaction-aware insertion
as a step toward expressive video editing.

\section*{LLM Usage Statement}
We used LLM to refine the manuscript, assist with figure preparation, and help develop research code. All model-suggested text and
prompts were reviewed, edited, or discarded by the authors.

{
    \small
    \bibliographystyle{ieeenat_fullname}
    \bibliography{main}
}

\clearpage
\setcounter{page}{1}
\maketitlesupplementary

\section{Additional Qualitative Results}
\label{sec:supp_qualitative}

\begin{figure*}[t]
    \centering
    \IfFileExists{figs/supp_qualitative_1.pdf}{
        \includegraphics[width=\textwidth]
        {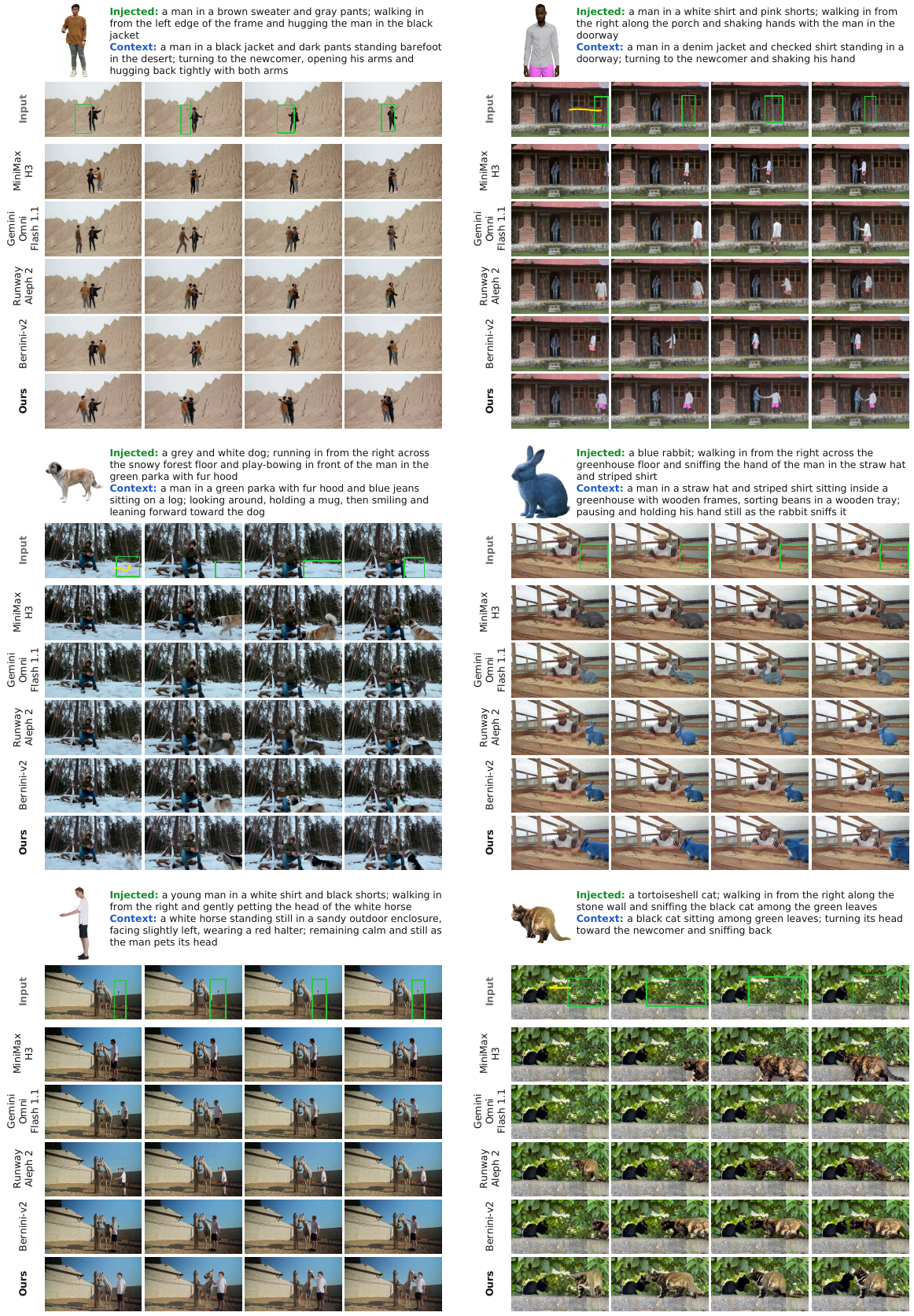}
    }{
        \fbox{\parbox[c][0.15\textheight][c]{0.94\textwidth}{
            \centering Additional qualitative comparison 1
        }}
    }
    \caption{Additional qualitative comparisons for
    interaction-aware video insertion.}
    \label{fig:supp_qualitative_1}
\end{figure*}

\begin{figure*}[t]
    \centering
    \IfFileExists{figs/supp_qualitative_2.pdf}{
        \includegraphics[width=\textwidth]
        {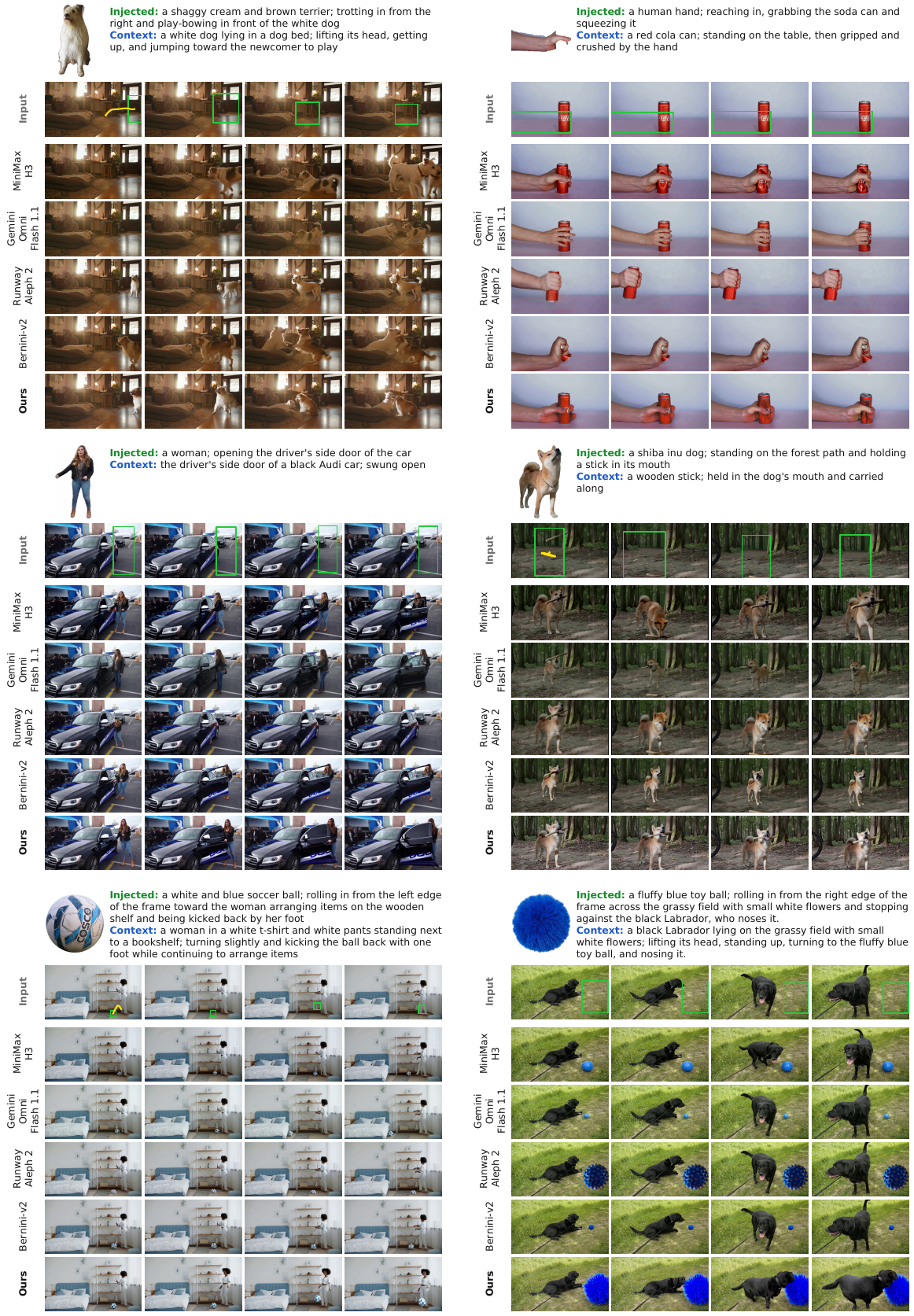}
    }{
        \fbox{\parbox[c][0.15\textheight][c]{0.94\textwidth}{
            \centering Additional qualitative comparison 2
        }}
    }
    \caption{Further examples of reference subject
    insertion and context response.}
    \label{fig:supp_qualitative_2}
\end{figure*}

Figures~\ref{fig:supp_qualitative_1}
and~\ref{fig:supp_qualitative_2} provide additional
qualitative comparisons for interaction-aware
video insertion. The comparisons show how each
method places the reference subject in the source
scene and whether the existing entities respond
as requested. The examples complement the
quantitative evaluation by showing how the
interaction unfolds over time.

\section{Baseline Details}
\label{sec:supp_baselines}

\paragraph{Shared evaluation protocol.}
For each test case, we use a shared editing
instruction that describes the reference subject,
its intended entry path or placement, the requested
interaction, and the expected response from the
existing entity. The baseline interfaces used in
our experiments do not accept explicit box
trajectories, so the instruction conveys the
intended motion and placement in natural language.
We use the source video and reference image as
visual inputs, with the keyframe adaptation
described below for Runway Aleph 2. We resample
the generated videos to 81 frames at
$832\times464$ resolution and 16 fps before
evaluation.

\paragraph{Gemini Omni Flash 1.1 Editing.}
We use Gemini Omni Flash 1.1
Editing~\cite{google2026geminiomni} to edit the
source video with the reference image and the
shared instruction. The instruction specifies
the actions of both the inserted subject and
the existing entity so the model can generate
the requested interaction.

\paragraph{Runway Aleph 2.}
We use Runway Aleph 2~\cite{runway2026aleph2}
with an edited keyframe. We composite the
reference subject into the first frame of the
source video at its intended initial location.
We then supply the source video, the edited
keyframe, and the shared instruction to guide
the edit over the clip.

\paragraph{Bernini-v2.}
We evaluate Bernini-v2~\cite{team2026bernini}
in its reference-guided video editing setting.
The model receives the source video and the
reference image, with the shared instruction
specifying the insertion and the intended
interaction.

\paragraph{UniVideo.}
We use UniVideo~\cite{wei2026univideo} for
multimodal instruction-based video editing.
The editing request combines the source video,
the reference image, and the shared instruction,
which describes how the reference subject should
enter the scene and interact with the existing
entity.

\paragraph{VIVA.}
We evaluate VIVA~\cite{cong2026viva} using
reference-guided instruction-based video editing.
We provide the source video, reference image,
and shared instruction. The instruction includes
the requested context response in addition to
the action of the inserted subject.

\paragraph{MiniMax H3.}
We use MiniMax H3~\cite{minimax2026h3} in its
reference-guided video editing setting. The
source video provides the scene to edit, the
reference image specifies the subject to insert,
and the shared instruction describes its
placement, motion, and interaction.

\section{Evaluation Metrics}
\label{sec:supp_metrics}

\subsection{Standard Metrics}
\label{sec:supp_standard_metrics}

We measure background preservation, reference
subject fidelity, appearance alignment, and
trajectory adherence. We use text-prompted SAM3
tracking~\cite{carion2026sam} to identify the
participating entities in each generated video.
The tracker runs independently of the specified
box trajectories. We then associate the detected
tracks with the corresponding participants for
region and trajectory evaluation.

\paragraph{Background PSNR (BG-PSNR).}
We compute PSNR between the generated video and
the source video outside the edit region. For
each frame, the edit region is the union of the
specified and detected participant boxes, dilated
by 16 pixels. This metric measures how well the
method preserves scene content outside the regions
where the participants are expected to move.

\paragraph{Reference CLIP image similarity (R-CLIP-I).}
We use CLIP ViT-B/32~\cite{radford2021learning}
to encode the inserted subject's masked crop
and the reference image. We compute their cosine
similarity in each evaluated frame and average
the resulting scores over time. The metric
measures whether the generated subject retains
the appearance of the reference.

\paragraph{Reference DINO similarity (R-DINO).}
We use DINO ViT-S/16~\cite{caron2021emerging}
to extract visual features from the inserted
subject's masked crop and the reference image.
We average the cosine similarity between their
features over the evaluated frames. This provides
a complementary measure of appearance fidelity
using self-supervised visual features.

\paragraph{Reference CLIP text similarity (R-CLIP-T).}
We compute CLIP cosine similarity between the
inserted subject's masked crop and the appearance
description in its local caption, then average
over the evaluated frames. We use the appearance
portion of the caption so the score reflects
visual attributes such as clothing, color, and
shape.

\paragraph{Mean intersection-over-union (mIoU).}
For each evaluated frame, we compute the intersection-over-union
between the detected bounding box of the inserted subject and
its specified box. We average these values over the evaluated
frames. Higher mIoU indicates closer agreement in both position
and spatial extent.

\paragraph{Centroid distance (CD).}
For each evaluated frame, we compute the Euclidean distance
between the centers of the detected and specified boxes of
the inserted subject, normalized by the frame diagonal. We
average these distances over the evaluated frames. Lower CD
indicates closer alignment with the specified trajectory.

\subsection{VLM-Based Evaluation}
\label{sec:supp_vlm_metrics}

We use Gemini 3.1 Pro~\cite{google2026gemini31pro}
as a VLM judge. In the first stage, the judge
interprets the requested edit from the source
video, reference image, and editing instruction.
This interpretation is shared across methods
for the same test case. In the second stage,
the judge independently evaluates each
anonymized candidate video using the source
video, reference image, and interpreted task.
All candidates use the same preprocessing
protocol, including resolution, frame rate,
and encoding, with audio removed.

\paragraph{Interaction.}
This score measures how well the generated
video realizes the requested interaction. The
judge considers whether the inserted subject
performs the intended action in relation to
the correct participant in the scene.

\paragraph{Reaction.}
This score measures how well the existing
entity responds to the inserted subject.
The judge considers whether the response
matches the request and occurs at an
appropriate point in the interaction.

\paragraph{Human preference study.}
We conduct a pairwise study with 30 participants. Each participant
compares \OURS against one of the six baselines on 20 video pairs,
with 10 pairs from TriAct-Custom and 10 from TriAct-VOID. For each
pair, participants select the output that better realizes the requested
interaction and, separately, the output that better depicts the
existing entity's reaction. Participants may indicate a tie for either
criterion. Each baseline receives 50 judgments per subset and criterion.
We report the percentage of judgments favoring \OURS, including ties
in the denominator. For each subset and criterion, we also compute
Spearman's $\rho$ across the six baselines between the corresponding samples' VLM scores
advantage of \OURS over each baseline and the corresponding human
preference rate.

\section{Interaction Data Construction Details}
\label{sec:supp_data}

We construct interaction training pairs from synthetic and
real-world videos. Each pair contains a source video $X$ with
one participant removed and a target video $Y$ showing the full
interaction. The removed participant serves as the insertion
subject, and the remaining participant serves as the context
entity.

\subsection{Synthetic Interaction Pairs}
\label{sec:supp_synthetic_data}

\paragraph{Scene and action selection.}
We place HUMOTO human--object animations in Unreal Engine scenes
and select segments containing interactions. For each segment,
we annotate the start of the interaction window and identify
the object to remove. We render each action from a wide view
and several object-centered views. The object-centered cameras
frame both participants, and we check their visibility along
the camera trajectory to reduce occlusion and truncation.

\paragraph{Matched rendering.}
For each viewpoint, we render the full interaction, a variant
without the object, and a variant without the human. All three
renders use the same camera motion and lighting. In each removal
variant, the remaining participant follows its original animation.
If a scene is too dark, we rerender all three variants with the
same fill light. We retain viewpoints for which all three variants
render successfully and have the expected frame count.

\paragraph{Tracking and quality control.}
Differences between the full render and each removal variant
help locate the removed participant. We use these cues with
text-prompted SAM3 tracking and reinitialize tracking in
overlapping temporal chunks to limit drift. CoTracker3 follows
points seeded within each entity mask. We discard poorly
exposed clips, clips with insufficient participant visibility,
and clips with persistently unstable difference cues. When
the difference cues are weak, we use detection confidence to
assess the track. We extract the appearance reference as a
masked crop from a frame in which the insertion subject is
clearly visible.

\paragraph{Captioning and pair assembly.}
We overlay the two participants' point tracks in distinct
colors and provide the annotated video to Qwen3-VL along with
the available object and interaction annotations. The model
generates a local caption for each participant describing its
appearance and actions in temporal order. Each retained view
yields two pairs. The object-absent render serves as the source
for object insertion, and the human-absent render serves as
the source for human insertion. Both pairs use the full render
as the target. This process yields approximately 49K synthetic
pairs.

\subsection{Real Interaction Pairs}
\label{sec:supp_real_data}

\paragraph{Coarse interaction screening.}
We screen HOIGen-1M in two passes using uniformly sampled
frames. The first pass selects human--object interactions
with visible contact, an observable effect on the object,
and a recognizable phase before contact or after release.
The second pass revisits selected rejected clips to recover
other combinations of people, animals, and objects. It looks
for visible contact between distinct, segmentable participants
and also accepts candidates without a clear state change.
We check the VLM's structured responses for confidence and
visual evidence, and exclude ambiguous or heavily occluded
clips.

\paragraph{Shot selection and temporal verification.}
We detect shot boundaries and select a single shot that
overlaps the candidate interaction. Using a denser sequence
of frames, the VLM verifies that the shot contains one
coherent event, identifies its participants, and locates
the relevant action phases. Brief contact requires a
visible approach or release phase. Sustained contact can
occupy the entire shot. The review can also retain clear
coordination if the denser frames show that contact did
not occur. We discard shots with internal cuts, insufficient
temporal evidence, or participants that cannot be reliably
identified and segmented at the start. The VLM produces
an instance-specific grounding phrase and a local caption
for each participant. We resample the selected shot to the
training frame count.

\paragraph{Tracking and mask audit.}
We use the grounding phrases and local captions to guide
SAM3 segmentation and propagation. We probe several frames
to find a valid initialization for each participant, then
use CoTracker3 to track points inside the masks. We reject
tracks with insufficient visibility, implausible mask sizes,
abrupt changes in area or position, excessive overlap, or
persistent fragments along the image border.

\paragraph{Reference extraction and removal.}
For each participant, we extract a masked reference crop
from a frame in which it is clearly visible. We retain
clips in which both participants are visible in the first
frame so that either can serve as the context entity.
We run UnderEraser separately with each participant's mask.
Each removal produces a source video, with the removed
participant as the insertion subject and the original clip
as the target. This process yields approximately 95K
real-world pairs.

\subsection{Shared Training Conditions}
\label{sec:supp_pair_conditioning}

Both pipelines provide a source video, a target video, a
masked reference crop, and a bounding-box trajectory and
local caption for each participant. We rasterize the target
trajectories to define the object-synthesis regions. For the
context entity, we also construct a background-inpainting
region from a sampled piecewise-linear box trajectory that
starts at its first visible box. The displacement scale is
derived from the entity's observed motion. We mask the union
of the context entity's synthesis and inpainting regions
after the first frame to reduce access to residual interaction
cues while retaining its initial appearance. Each local caption
remains associated with the corresponding entity and boxes.

\end{document}